%% file: main.tex
\documentclass[10pt,twocolumn,letterpaper]{article}
\usepackage[pagenumbers]{cvpr}
\input{preamble}
\usepackage{stfloats}
\usepackage{microtype}

\definecolor{cvprblue}{rgb}{0.21,0.49,0.74}
\usepackage[hypertexnames=false,pagebackref,breaklinks,colorlinks,allcolors=cvprblue]{hyperref}
\hypersetup{
    pdftitle={PanoExchange: Consistent Multi-Agent World Modeling with a Shared Panoramic State},
    pdfauthor={Haowen Sun, Yiwei Zhang, Ruian Zeng, Yanran Zhang, Wenzhao Zheng, Jie Zhou, Yap-Peng Tan, Jiwen Lu}
}

\title{PanoExchange: Consistent Multi-Agent World Modeling\\with a Shared Panoramic State}
\author{%
Haowen Sun$^{1,*}$\quad Yiwei Zhang$^{1,*}$\quad Ruian Zeng$^{1}$\quad Yanran Zhang$^{1}$\\[2pt]
Wenzhao Zheng$^{1,2}$\quad Jie Zhou$^{1}$\quad Yap-Peng Tan$^{3}$\quad Jiwen Lu$^{1,\dagger}$\\[5pt]
{\normalsize $^1$Tsinghua University\qquad $^2$University of California, Berkeley\qquad $^3$VinUniversity}\\[2pt]
{\small $^*$Equal contribution\qquad $^\dagger$Corresponding author}%
}

\begin{document}
\microtypesetup{activate=false}
\twocolumn[{%
\renewcommand\twocolumn[1][]{#1}%
\maketitle
\vspace{-26pt}
\input{figures/fig_teaser}
\vspace{1.1\baselineskip}
}]
\begingroup
\renewcommand{\endabstract}{\par}
\input{sec/0_abstract}
\endgroup
\begingroup
\makeatletter
\renewcommand{\paragraph}{\@startsection{paragraph}{4}{\z@}%
  {10pt plus 1.5pt minus 1pt}{-0.8em}{\normalfont\normalsize\bfseries}}
\makeatother
\clubpenalties 4 10000 10000 10000 0
\brokenpenalty=10000
\widowpenalty=2500
\input{sec/1_introduction}
\setlength{\dbltextfloatsep}{13pt plus 1pt minus 1pt}
\input{sec/2_related_work}
\input{sec/3_method}
\input{sec/4_dataset}
\setlength{\textfloatsep}{12pt plus 2pt minus 2pt}
\setlength{\dbltextfloatsep}{12pt plus 1pt minus 1pt}
\begingroup
\setlength{\dblfloatsep}{12pt plus 1pt minus 1pt}
\clubpenalties 2 10000 0
\widowpenalty=10000
\captionsetup{skip=5pt}
\microtypesetup{activate=true}
\brokenpenalty=1800
\input{sec/5_experiments}\par
\endgroup
\microtypesetup{activate=false}
\input{sec/6_conclusion}
\par
{\interlinepenalty=10000
\input{sec/7_llm_statement}\par}
{
    \microtypesetup{activate=true}
    \interlinepenalty=10000
    \fontsize{9}{10.8}\selectfont
    \setlength{\bibsep}{1pt plus 0.3pt}
    \bibliographystyle{ieeenat_fullname}
    \bibliography{main}
}
\endgroup
\microtypesetup{activate=false}
\setlength{\textfloatsep}{12pt plus 2pt minus 2pt}
\setlength{\dbltextfloatsep}{14pt plus 2pt minus 2pt}
\input{sec/X_supplementary}

\end{document}

%% file: preamble.tex
\usepackage{booktabs}
\usepackage{tabularx}
\usepackage{multirow}
\usepackage{colortbl}
\usepackage{mathtools}
\usepackage{xspace}
\usepackage{tikz}
\usetikzlibrary{arrows.meta,positioning,calc,fit,backgrounds}
\newcommand{\method}{PanoExchange\xspace}
\newcommand{\panoattn}{PanoExchange Attention\xspace}

\definecolor{panocolor}{HTML}{26776B}
\definecolor{viewcolor}{HTML}{3C67A1}
\definecolor{inkcolor}{HTML}{263344}
\definecolor{PanoTableTier}{HTML}{F3F3F3}
\definecolor{PanoTableOurs}{RGB}{234,227,239}
\newcommand{\panotablebest}[1]{\textbf{#1}}
\newcommand{\panotablesecond}[1]{\underline{#1}}

%% file: figures/fig_teaser.tex
\begin{center}
\captionsetup{type=figure}
\includegraphics[width=\textwidth]{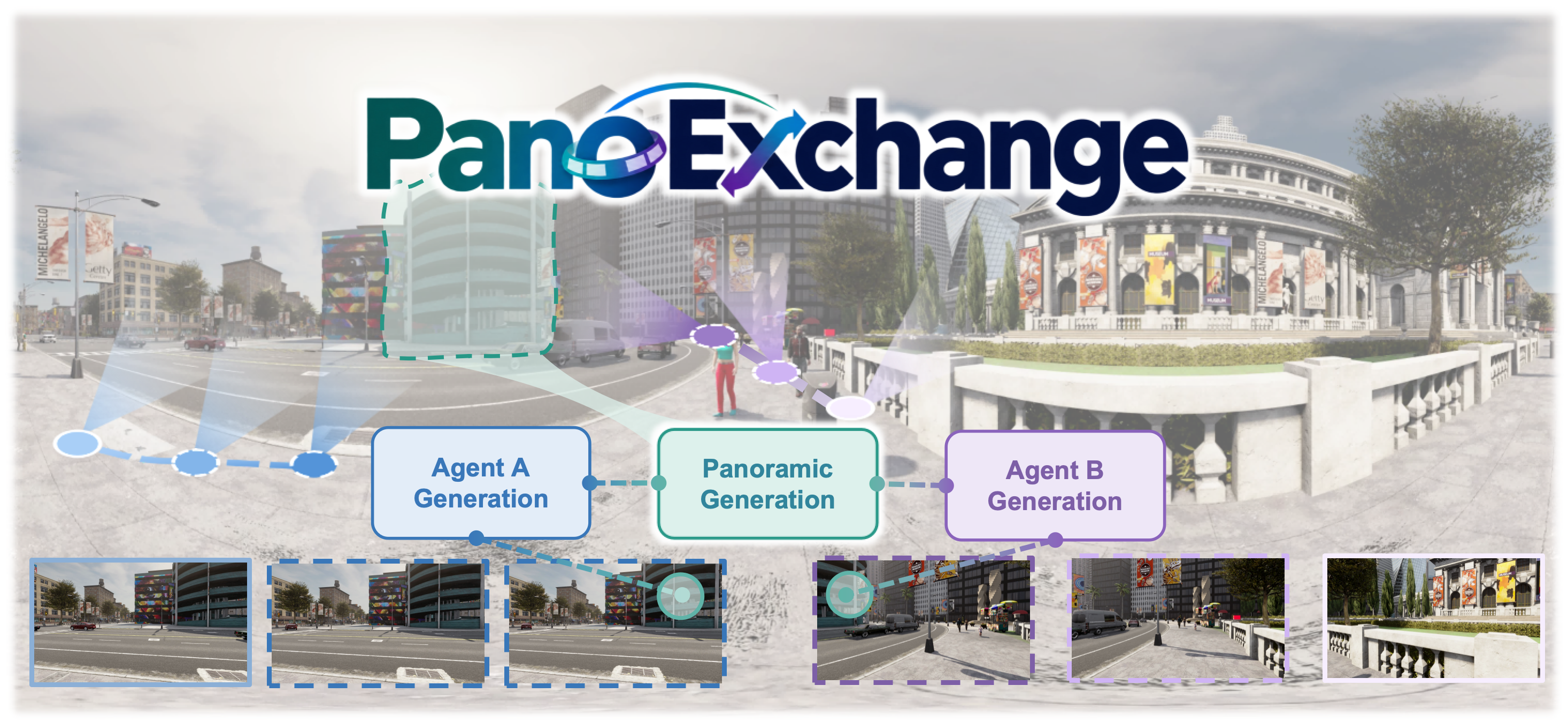}
\vspace{-4.45mm}
\captionof{figure}{\textbf{One shared world across moving viewpoints.} \method jointly generates agents' perspective videos and a shared panoramic video. The blue and purple trajectories illustrate two agents exploring the same environment, with bidirectional feature exchange connecting their local predictions through the evolving panoramic state.}
\label{fig:teaser}
\end{center}

%% file: sec/0_abstract.tex
\begin{abstract}

Multi-agent world models aim to generate consistent observations of a shared, evolving environment from different viewpoints. However, the limited coverage of individual perspective views makes it difficult to maintain global consistency across agents even when individual predictions are plausible. Our key insight is to reformulate multi-agent generation as joint prediction of an explicit shared scene state and the agents' observations. We use panoramic video since it provides context in all viewing directions while retaining the 2D frame structure used by pretrained video generators. Based on this insight, we present \textbf{\method}, a two-stage framework for joint panoramic and perspective video generation. We first use depth-guided scene alignment to project the initial observations into a sparse panorama and complete it to initialize the shared panoramic state. During joint generation, we propose \panoattn for bidirectional feature exchange based on geometry-guided token correspondences, allowing the perspective streams to contribute local evidence and retrieve evolving panoramic context. We further construct the PanoXAgent dataset through an agentic pipeline, pairing synchronized perspective and panoramic videos with camera poses, actions, and text annotations across three levels of camera motion. Quantitative and qualitative results demonstrate the effectiveness of \method in generating high-quality multi-agent videos with improved consistency in jointly visible regions.
Project Page: \mbox{\small\url{https://haowensun-me.github.io/panoexchange}}

\end{abstract}

%% file: sec/1_introduction.tex
\section{Introduction}
\label{sec:intro}

World models allow agents to visualize how their environment changes in response to given actions~\cite{worldmodels}. Recent video world models extend this capability to visual simulation for robotics, autonomous driving, and interactive environments~\cite{cosmos,multiworld}. In these settings, multiple agents observe the same event from different positions over time, and consistency across agents is especially important. This calls for multi-agent world models whose predictions agree on how the shared scene evolves while reflecting each agent's viewpoint.

Recent multi-agent world models couple the agents' perspective videos through shared scene representations or joint attention~\cite{multiworld,gammaworld,worldweaver,prismaworld}. These interactions connect the agents' predictions, but the perspective videos themselves cover only parts of the environment, leaving unobserved regions ambiguous for each agent. Even plausible predictions for individual views may disagree on the structure and appearance of the same environment.

To this end, we propose to model a \textbf{shared panoramic state} alongside the agents' perspective observations. Our key insight is to reformulate multi-agent generation as joint prediction of an explicit shared scene state and the agents' observations. A panoramic video is suitable since it provides context in all viewing directions while retaining the 2D frame structure adopted by pretrained video generators. Through bidirectional feature exchange, the perspective streams
contribute local evidence to the panoramic state and retrieve
shared context to guide their predictions. This connects the
agents' videos through a common visual reference as their
viewpoints change, as shown in Figure~\ref{fig:teaser}.

Based on this insight, we propose \textbf{\method}, a multi-agent world modeling framework that jointly generates a panoramic video and the agents' perspective videos given the initial perspective images, camera trajectories, and text descriptions. Our framework consists of two stages, \textit{i.e.}, shared panorama initialization and joint generation. We first use depth-guided scene alignment to project the agents' initial views into a sparse panorama and complete it to obtain the shared initial panorama. Based on the generated panoramic image, we then jointly denoise the panoramic and perspective streams. To exchange information between perspective and panoramic views, we introduce \panoattn into the diffusion Transformers (DiTs). Based on geometry-guided token correspondences, \panoattn locates candidate tokens and exchanges their current hidden features bidirectionally.

To support training and evaluation, we construct \textbf{PanoXAgent}, a synchronized multi-view dataset with both perspective and panoramic views, camera poses, actions, and text annotations. Each sequence pairs multiple independently moving perspective cameras with a panoramic camera whose position and orientation are the averages of those of the perspective cameras at each timestamp. We adopt an agentic pipeline for construction. The capture protocol defines three levels of camera motion with varying view overlap, providing a controlled setting for studying consistency across viewpoints. We further validate our method on this dataset through quantitative and qualitative comparisons and ablation studies. Our contributions are summarized as follows.

\begin{itemize}
    \item We introduce \method, a multi-agent world model that constructs one panoramic reference from posed initial observations and jointly predicts its evolution with the agents' perspective videos.
    \item We develop \panoattn, a geometry-guided module for bidirectional feature exchange between panoramic and perspective views.
    \item We construct PanoXAgent, a synchronized multi-view dataset for studying consistency under varying camera motion and view overlap.
\end{itemize}

%% file: sec/2_related_work.tex
\section{Related Work}
\label{sec:related}

\paragraph{Multi-agent video world models.} Camera-control methods condition video generation on prescribed
motion~\cite{cameractrl,motionctrl}, while multi-view models synchronize
videos through cross-view attention~\cite{cvd,syncammaster,cavia}.
Recent multi-agent models extend joint generation to distinct agent
viewpoints and controls~\cite{multiworld,gammaworld,prismaworld,meworld},
while world-state registers and evidence routing maintain and update
shared context~\cite{worldweaver,consistworld}.
These mechanisms coordinate local predictions, but the perspective
streams still provide only partial visual coverage.
\method complements these streams with one jointly generated panoramic
video that provides shared evolving visual context and is connected to the perspective streams of spatially separated agents.

\input{figures/fig_overview}

\paragraph{Panoramic generation and cross-view interaction.} A panorama provides broad angular context for generating local observations. Correspondence-aware diffusion couples perspective views or panoramic and perspective branches~\cite{mvdiffusion,panfusion}, and panoramic video models adapt diffusion to full-surround sequences~\cite{dvd360,videopanda}. AlayaVista~\cite{alayavista} and PAWA~\cite{pawa} use panoramic states for perspective video generation. PAWA pairs a perspective view with a co-centered panorama for each player, enabling ray-aligned attention. Sharing one panorama across spatially separated agents, however,
makes correspondence depend on depth and camera translation.
\panoattn therefore uses initial surface geometry to identify candidate
token correspondences for bidirectional feature exchange.

\paragraph{Scene evolution beyond local visibility.} Scene persistence requires both retaining observations and predicting events outside the current view. Memory banks~\cite{worldmem,vmem} and 3D scene caches~\cite{gen3c,spatia,voyager} preserve previously observed content for later generation. LiveWorld~\cite{liveworld} models out-of-sight entity dynamics, while World Observer~\cite{worldobserver} couples perspective actors with independently positioned panoramic observers through geometric warping and appearance references. Our focus is on consistency across independently moving agent viewpoints. The jointly generated panoramic state provides a shared visual reference that connects partial observations through bidirectional feature exchange.

%% file: figures/fig_overview.tex
\begin{figure*}[t]
\centering
\includegraphics[width=\textwidth,pagebox=cropbox]{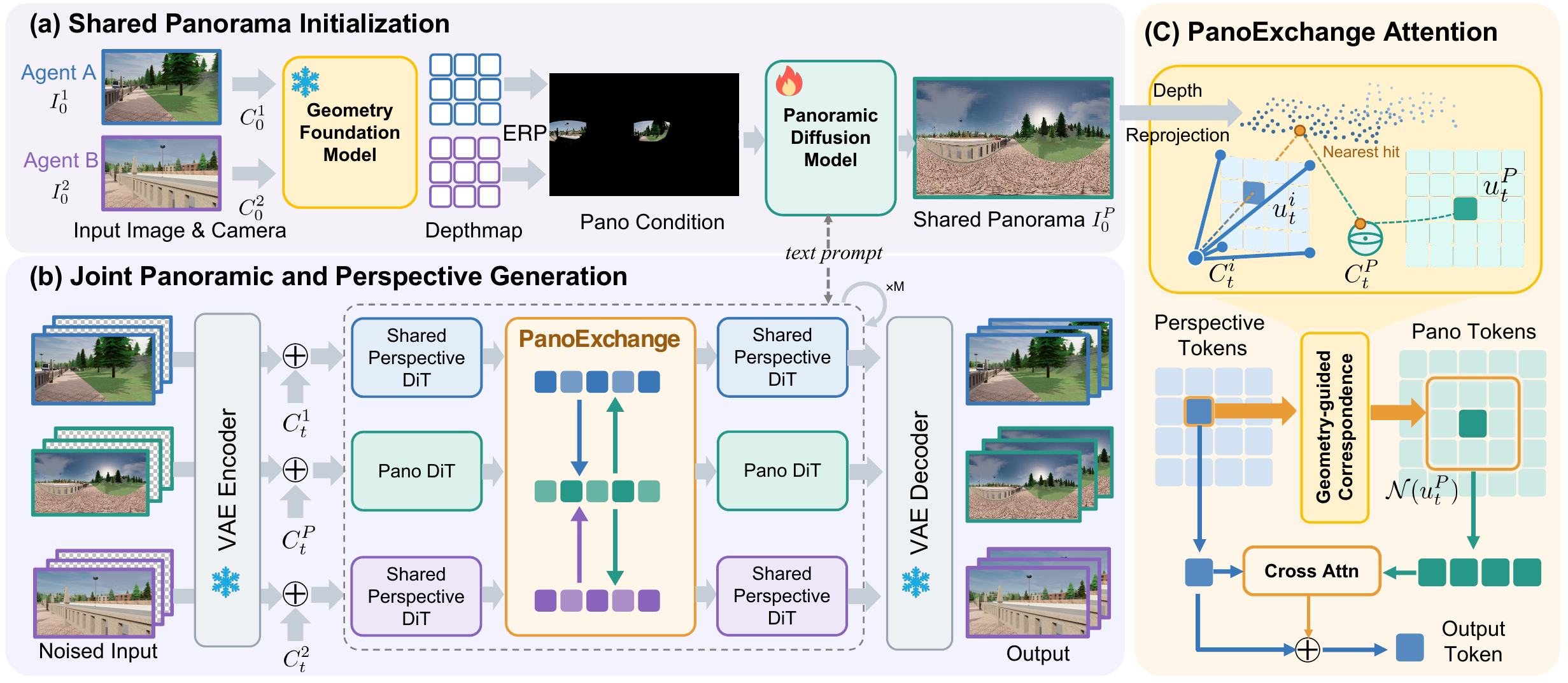}

\caption{\textbf{PanoExchange overview.} (a) Depth estimated from posed perspective images is used to reproject observations to a common panoramic center, and a panoramic diffusion model completes the sparse condition to obtain $I_0^{P}$. (b) The initialized panorama and agent observations condition joint generation along the prescribed camera trajectories. \panoattn exchanges current features bidirectionally between the panoramic and perspective streams. (c) The attention inset shows a perspective query retrieving geometrically corresponding panoramic tokens and incorporating their features through a residual update. A and B illustrate two of the $N$ agents.}
\label{fig:overview}
\end{figure*}

%% file: sec/3_method.tex
\section{Method}
\label{sec:method}

Our goal is to reformulate multi-agent world modeling as joint prediction of an explicit shared panoramic state and the agents' perspective observations. As illustrated in Figure~\ref{fig:overview}, we propose \method as a two-stage framework, including shared panorama initialization and joint panoramic and perspective generation, which will be detailed in this section.

\subsection{Task Formulation}
\label{sec:task}
We formulate the multi-agent world modeling task for $N$ agents indexed by $i=1,\ldots,N$. Given their initial images $\{I_0^i\}_{i=1}^N$ at timestamp $t=0$, calibrated camera trajectories $\{C^i_{0:T}\}_{i=1}^N$, and text condition $y$, multi-agent world models aim to predict each agent's future perspective frames $I_{1:T}^i$ along the given trajectories. We model the conditional distribution with parameters $\theta$ as
\begin{equation}
    p_\theta\!\left(\{I_{1:T}^i\}_{i=1}^{N}\,\middle|\,\{I_0^i,C_{0:T}^i\}_{i=1}^{N},y\right).
    \label{eq:perspective-distribution}
\end{equation}
Although existing approaches~\cite{gammaworld,multiworld} are effective for perspective video generation, this formulation leaves implicit how a changing environment should be reflected consistently across agents. Our key insight is to use a panoramic video $I_{0:T}^{P}$ as a shared evolving state that connects the agents' local predictions through bidirectional feature exchange. We therefore model the joint distribution of the perspective and panoramic videos through shared panorama initialization followed by joint video generation,
\begin{equation}
\begin{aligned}
    &p_\theta\!\left(\{I_{1:T}^i\}_{i=1}^N,I_{0:T}^P\,\middle|\,\{I_0^i,C_{0:T}^i\}_{i=1}^N,y\right)\\
    &\quad=p_{\theta_1}\!\left(I_0^{P}\,\middle|\,\{I_0^i,C_0^i\}_{i=1}^{N},y\right)\\
    &\quad\cdot p_{\theta_2}\!\left(\{I_{1:T}^i\}_{i=1}^{N},I_{1:T}^{P}\,\middle|\,\{I_0^i,C_{0:T}^i\}_{i=1}^{N},I_0^{P},y\right).
\end{aligned}
    \label{eq:panoramic-factorization}
\end{equation}

Marginalizing over $I_{0:T}^P$ gives Eq.~\eqref{eq:perspective-distribution}. The two terms in Eq.~\eqref{eq:panoramic-factorization} correspond to shared panorama initialization in Section~\ref{sec:initialization} and joint video generation in Section~\ref{sec:exchange}, respectively.

\subsection{Shared Panorama Initialization}
\label{sec:initialization}

Shared panorama initialization aims to construct a common panoramic view for all agents. Considering that the initial images cover only parts of the scene, we adopt depth-guided scene alignment to fuse the observations and use their panoramic projection to guide panorama completion.

\paragraph{Depth-guided scene alignment.} To align all initial views in the same coordinate system, we first predict depth maps $\{\hat D_0^i\}_{i=1}^N$ from the initial images $\{I_0^i\}_{i=1}^N$ with Depth Anything~3 (DA3)~\cite{depthanything3} conditioned on the calibrated poses $\{C_0^i\}_{i=1}^N$. Based on these poses, we then back-project valid pixels into world coordinates with their original colors. The pointwise confidence score of DA3 is used to filter out unreliable depth estimates before projection.

\paragraph{Panorama completion.} We then render the aligned points into a shared panoramic camera $C_0^P$ via equirectangular projection (ERP). At each timestamp $t$, we define the position and orientation of $C_t^P$ as the average position and average orientation of all perspective cameras $\{C_t^i\}_{i=1}^N$, respectively. For each pixel in the panoramic image, we use a z-buffer to retain the closest point and ensure the correct depth ordering. Therefore, we can obtain a sparse panorama condition $\tilde I_0^{P}$ that preserves the visible parts of the scene. Finally, conditioned on $\tilde I_0^{P}$ and its validity mask, we use an image generation model~\cite{fluxfill} with the panoramic adaptation of Gimbal360~\cite{gimbal360} to complete the shared panorama $I_0^P$, as illustrated in Figure~\ref{fig:overview}(a).

\subsection{Joint Panoramic and Perspective Generation}
\label{sec:exchange}

As shown in Figure~\ref{fig:overview}(b), starting from the completed panorama $I_0^P$ and the initial perspective images, we use a joint generation framework to couple the $N$ perspective streams with the panoramic stream. Joint generation is based on pretrained video diffusion models~\cite{wan22} with a shared latent space. We use \panoattn to exchange features across streams.

\paragraph{Geometry-guided token correspondence.} To connect corresponding regions between the perspective views and the panoramic view, we design a geometry-guided token correspondence strategy. When the perspective and panoramic views share the same camera center~\cite{pawa}, their correspondence depends only on the viewing direction. In our multi-agent setting, the camera centers differ, so the correspondence also depends on scene depth. Specifically, we first estimate depth from six perspective crops of the initialized panorama $I_0^P$. We back-project these depths together with those of the initial perspective images to construct a triangular mesh. For each patch token of the $i$-th perspective view at timestamp $t$, we cast rays from the camera center through the patch center and four nearby points, retaining up to two distinct surface hits (Appendix~\ref{app:pano-architecture}). For a ray through image coordinate $u^i_t=(u^i_t(x),u^i_t(y))$, the nearest valid intersection with the initial mesh gives the ray depth $D_t^i(u^i_t)$. For each retained hit, we then project the 3D point into the panoramic image at the same timestamp to obtain the corresponding panoramic token location $u^P_t$ as
\begin{equation}
    u^P_t=\pi_P\!\left(\pi_i^{-1}\!\left((u^i_t,D_t^i(u^i_t));C_t^i\right);C_t^P\right),
    \label{eq:token-correspondence}
\end{equation}
where $\pi_i^{-1}$ back-projects $u^i_t$ with ray depth $D_t^i(u^i_t)$ into world coordinates using camera pose $C_t^i$, and $\pi_P$ applies ERP projection using camera pose $C_t^P$ and converts the result to normalized coordinates on the panoramic token grid. We retain the correspondence if the projected point is visible from the panoramic camera. Similarly, we establish correspondences from the panoramic view to the perspective views by reversing the projection.

\paragraph{\panoattn.} Based on the geometry-guided token correspondence $(u^i_t, u_t^P)$, we further design \panoattn to facilitate feature exchange between the panoramic and perspective streams, as shown in Figure~\ref{fig:overview}(c). Given the perspective feature $f_{u^i_t}$, we construct a local $3\times3$ neighborhood $\mathcal N(u^P_t)$ around each corresponding panoramic token location $u^P_t$. We sample the nine features by bilinear interpolation, wrapping around the ERP seam. Specifically, we use a multi-head attention mechanism to update the input feature $f_{u^i_t}$ with the panoramic features $\{h_v\}_{v\in\mathcal N(u^P_t)}$. 

For one head and one projected location, the update is
\begin{equation}
\begin{split}
    \alpha_{u_t^i,v}
    &=
    \operatorname{softmax}_{v \in \mathcal{N}(u_t^P)}
    \left(
        \frac{
            q_{u_t^i}^\top k_v
        }{\sqrt{d}}+b_{u_t^i,v}
    \right), \\
    \widetilde{f}_{u_t^i}
    &=
    f_{u_t^i}
    +
    W_O \left(
        \sum_{v \in \mathcal{N}(u_t^P)}
        \alpha_{u_t^i,v}\, W_V h_v
    \right),
\end{split}
\label{eq:attention}
\end{equation}
where $q_{u_t^i}$ and $k_v$ are the normalized query and key projections, $d$ is the head dimension, and $b_{u_t^i,v}$ is a geometry-dependent bias. $W_V$ and $W_O$ are the value and output projections, respectively. We adopt a residual connection to retain the original hidden feature. In this way, the perspective feature is updated with the corresponding panoramic features. Similarly, we update the panoramic feature with the corresponding features from all visible perspective views. If no valid correspondence is available, the feature remains unchanged.

\input{figures/fig_dataset}

\paragraph{Generation pipeline.} Our joint generation pipeline includes a shared VAE for both perspective and panoramic views and two DiTs~\cite{dit} based on Wan~2.2~\cite{wan22}. All perspective streams share one camera-controlled DiT, while the panoramic stream uses the other. We insert \panoattn at 14 intermediate layers to exchange features across streams. After joint denoising of the DiT pipeline, the VAE decodes the latent streams into the panoramic video $I_{0:T}^{P}$ and the perspective videos $\{I_{0:T}^{i}\}_{i=1}^{N}$. The panoramic video depicts the shared scene evolution, while each perspective video presents the corresponding agent's observations along its prescribed camera trajectory.

\subsection{Training Objectives}
\label{sec:training}

Since \method consists of two stages, we adopt a two-stage training strategy. We first train the shared panorama initialization stage. Keeping the VAE and text encoders frozen, we adapt the backbone with a flow matching loss~\cite{flowmatching}. We then train the panoramic stream together with all $N$ perspective streams via joint video generation. We average the losses over the perspective streams and weight the panoramic loss by $\lambda_P$. The flow matching loss for the second stage is thus given by
\begin{equation}
    \mathcal L_{\mathrm{flow}}^{\mathrm{S2}}=\frac{1}{N}\sum_{i=1}^{N}\mathcal L_{\mathrm{flow}}^i+\lambda_P\mathcal L_{\mathrm{flow}}^P,
    \label{eq:flow-loss}
\end{equation}
where $\mathcal L_{\mathrm{flow}}^i$ and $\mathcal L_{\mathrm{flow}}^P$ measure the noise-weighted flow matching error between predicted and target flows for agent $i$ and the panoramic stream, respectively. We set $\lambda_P=0.25$ in our experiments.

%% file: figures/fig_dataset.tex
\begin{figure*}[t]
\centering
\includegraphics[width=\textwidth,pagebox=cropbox]{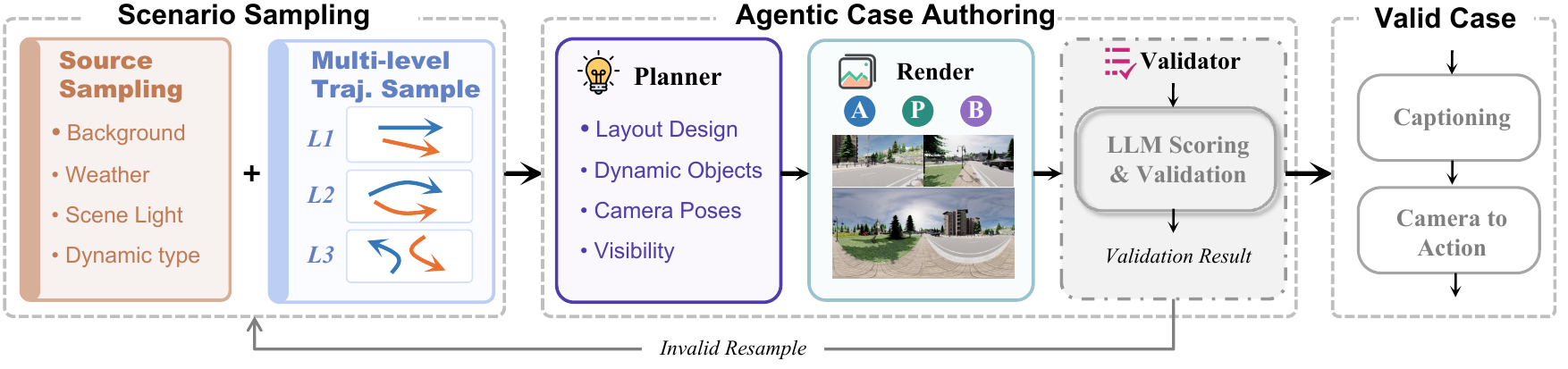}
\caption{\textbf{PanoXAgent data construction.} Scenario sampling combines scene conditions with three levels of camera motion. A Planner specifies each case, a Renderer produces synchronized perspective and panoramic views, and a Validator uses LLM scoring to return rejected cases for resampling. We caption accepted cases and derive action annotations from the camera trajectories.}
\label{fig:dataset}
\end{figure*}

%% file: sec/4_dataset.tex
\section{Dataset Construction}
\label{sec:data}

To study multi-agent consistency across changing viewpoints, we construct PanoXAgent for training and evaluation. The dataset combines synchronized perspective and panoramic videos with captions, camera trajectories, and action annotations, organized into three levels of camera motion. More details can be found in Appendix~\ref{app:pano-dataset}.

\paragraph{Hierarchical scenario sampling.} We begin our dataset construction by adopting a hierarchical scenario sampling approach. Specifically, we first sample scenarios from CARLA~\cite{carla} and SimWorld~\cite{ye2025simworld}. As shown in Figure~\ref{fig:dataset}, we randomly vary the backgrounds, weather, lighting, and dynamic content. We further sample multi-agent trajectories at three levels of camera motion, as shown in Figure~\ref{fig:trajectory-bev} (Appendix~\ref{app:pano-trajectory-sampling}). \textit{L1} uses approximately straight paths with similar viewing directions. \textit{L2} introduces curved paths and independent changes in orientation. \textit{L3} includes large turns and diverging motion. This hierarchy tests whether agents' predictions remain compatible as their observations increasingly differ.

\paragraph{Agentic case authoring.} Based on these sampled scenarios, we design an agentic case construction loop. We use an agentic planner to specify scene layout, dynamic objects, camera poses, and visibility constraints. The renderer synchronizes multiple independently moving perspective cameras with a panoramic rig whose position and orientation follow the average position and orientation of the perspective cameras at each timestamp. Six co-located cameras capture the cube faces simultaneously to form an ERP panorama. The validator finally uses LLM scoring to assess each rendered case and returns rejected cases for resampling. For each accepted case, we generate a text caption and derive action annotations from the camera trajectories.

%% file: sec/5_experiments.tex
\begin{table*}[!t]
  \input{tables/tab_main}
  \par\vspace{8pt}
  \captionsetup{type=table}
  \input{tables/tab_multi_agent}
\end{table*}

\section{Experiments}
\label{sec:experiments}
We carry out experiments to evaluate the effectiveness of our method. We first introduce the basic experimental settings in Section~\ref{sec:experimental-setup} and then present the quantitative and qualitative results in Sections~\ref{sec:quantitative-results} and~\ref{sec:qualitative-results}, respectively. Finally, we show our ablation studies in Section~\ref{sec:ablation}.

\subsection{Experimental Setup}
\label{sec:experimental-setup}

\paragraph{Datasets.}
We conduct experiments on PanoXAgent, which combines CARLA~\cite{carla} and SimWorld~\cite{ye2025simworld} data across three levels of camera motion, as described in Section~\ref{sec:data}. The training set contains 21,690 samples. For Table~\ref{tab:main-quality}, we use 533 two-agent test samples across all three levels. Each two-agent sample consists of two synchronized perspective videos and a panoramic video. We further evaluate 50 three-agent and 50 four-agent cases. We use~\mbox{77-frame} clips at 15~fps, with perspective and panoramic resolutions of $480 \times 832$ and $480 \times 960$, respectively. More details of our dataset are provided in Appendix~\ref{app:pano-dataset}.

\paragraph{Implementation details.}
We train the two stages separately. In stage 1, we fine-tune the pretrained FLUX model~\cite{fluxfill,gimbal360} at a resolution of $960 \times 1920$ for 6,000 steps with a learning rate of $5 \times 10^{-5}$. In stage 2, we initialize the perspective and panoramic DiTs with Wan2.2-Fun Camera Control and Wan~2.2 TI2V-5B~\cite{wan22}, respectively. We jointly optimize the exchange modules and the rank-64 LoRA adapters with a learning rate of $1 \times 10^{-5}$. In both stages, we use AdamW as the optimizer and BF16 mixed precision throughout. Additional settings are provided in Appendix~\ref{app:pano-implementation}.

\paragraph{Baselines and metrics.} We compare \method with MultiWorld~\cite{multiworld}, Solaris~\cite{solaris}, and Gamma-World~\cite{gammaworld}. We fine-tune their released checkpoints on PanoXAgent. For Gamma-World, we evaluate the bidirectional version. In \method, the perspective streams use captions of their initial views, while the panoramic stream uses a description of the reference panoramic video. Appendix~\ref{app:pano-baselines} describes the baseline settings. We measure the image quality with PSNR, SSIM~\cite{wang2004ssim}, and LPIPS~\cite{zhang2018lpips}. We also use FID~\cite{parmar2022cleanfid} and FVD~\cite{unterthiner2018fvd} to assess image and video distribution quality, respectively. We exclude the initial frame from evaluation.

\subsection{Quantitative Results}
\label{sec:quantitative-results}
\paragraph{Two-agent generation.}
Table~\ref{tab:main-quality} shows the two-agent generation results for each trajectory level. Compared with MultiWorld, Solaris, and Gamma-World, our method achieves the best results on all five metrics at each level.

Notably, L3 poses substantial challenges to both video generation and multi-agent consistency, as large camera turns reveal previously unseen regions and diverging trajectories reduce cross-agent view overlap. Even under these conditions, \method improves PSNR from 16.87 to 18.20\,dB and reduces LPIPS from 0.4398 to 0.3056 compared with Gamma-World.

Together, these results show gains in both fidelity to the reference frames and
distributional video quality across different trajectory settings.

\begin{table*}[!t]
  \setlength{\aboverulesep}{2.6pt}
  \setlength{\belowrulesep}{3.4pt}
  \begin{minipage}[t]{\columnwidth}
    \input{tables/tab_overlap}
  \end{minipage}\hfill
  \begin{minipage}[t]{\columnwidth}
    \input{tables/tab_multi_agent_overlap}
  \end{minipage}
  \par\vspace{12pt}
\end{table*}

\begin{figure*}[!t]
  \captionsetup{skip=8pt}
  \input{figures/fig_qualitative_comparison}\par\vspace{9pt}
\end{figure*}

\paragraph{Generation with more agents.}
Besides the default two-agent setting, we further evaluate \method and Gamma-World~\cite{gammaworld} with three and four agents. As shown in Table~\ref{tab:multi-agent}, our method still outperforms Gamma-World on all five metrics. These results show that \method can extend from two agents to additional perspective
streams while still using a single shared panorama.

\paragraph{Fidelity and consistency in jointly visible regions.}
To evaluate multi-agent consistency, we assess quality in the jointly visible region, defined as the set of pixels visible in both agents' views. Specifically, we use ground-truth (GT) depth and camera poses to reproject pixels between views and apply visibility and depth-consistency checks to retain mutually visible regions. Within these regions, overlap PSNR and SSIM compare each generated image with its corresponding ground-truth image, measuring fidelity to the shared scene. We further report reprojection PSNR, SSIM, and MAE, which compare one generated view with the other after warping using GT-derived geometric correspondences, measuring cross-view appearance consistency. We evaluate both projection directions and use the same GT-derived masks and correspondences for all methods.

For two agents, \method outperforms the baselines on all five metrics (Table~\ref{tab:overlap}). Compared with Solaris, \method improves overlap PSNR from 15.54 to 16.94\,dB and reduces reprojection MAE from 0.118 to 0.104.

As shown in Table~\ref{tab:multi-agent-overlap}, \method also outperforms Gamma-World on all five metrics when results are aggregated across the three- and four-agent settings.

\begin{figure*}[!t]
  \input{figures/fig_panorama_initialization}
  \par\vspace{12pt}
  \captionsetup{type=figure}
  \input{figures/fig_perspective_panorama_generation}
\end{figure*}

\begingroup
\linespread{1.094}\selectfont
\subsection{Qualitative Results}
\label{sec:qualitative-results}

\brokenpenalty=10000
\paragraph{Comparison with existing methods.}
\looseness=1 We compare the visual results of our method with those of the baselines in the two-agent setting. As shown in Figure~\ref{fig:qualitative-comparison}, our method follows the reference viewpoint changes while preserving the street layout in both agents' videos. Gamma-World, in contrast, introduces a foreground lamppost absent from the reference and places a building facade too close to the road at $t=1$ and $t=2$. In Agent B's view, \method preserves the curve of the road and sidewalk, together with the brick row houses and their entrance steps. We attribute this preservation of scene structure in part to the shared panorama, which provides a common spatial reference for exchanging features at geometrically corresponding locations. More visual results can be found in Appendix~\ref{app:pano-qualitative}.

\paragraph{Shared panorama initialization.} Figure~\ref{fig:panorama-initialization} visualizes the results of the first stage, including the input perspective images, the sparse condition $\tilde I_0^{P}$, and the completed panorama $I_0^{P}$. Although the projected observations occupy only disconnected parts of the panoramic canvas, completion extends them into a full surrounding view.

\paragraph{Panoramic and perspective consistency.} Figure~\ref{fig:perspective-panorama-generation} shows the generated perspective frames together with the corresponding panoramic frames.

\par\endgroup
\looseness=1 In Case~1, Agent A makes a sharp turn toward the buildings, while Agent B continues to look along the sidewalk. In Case~2, Agent A turns toward the brick buildings as Agent B turns toward the fenced green space. The buildings, trees, and fences remain recognizable in the panorama, connecting both agents to a common scene~\mbox{layout.}
\paragraph{Attention maps of PanoExchange.} Figure~\ref{fig:attnmap} shows the attention maps of \panoattn in both directions, with perspective tokens as queries in the top row and a panoramic token as the query in the bottom row. In both cases, the queries attend to corresponding regions in the other view.

\begin{figure*}[!t]
  \begin{minipage}[c]{\columnwidth}
    \input{figures/fig_attention_map}
  \end{minipage}\hfill
  \begin{minipage}[c]{\columnwidth}
    \captionsetup{type=table}
    \input{tables/tab_ablation}
  \end{minipage}
\end{figure*}

\subsection{Ablation Studies}
\label{sec:ablation}
\looseness=-1 We compare three settings on the same subset of 200 two-agent test cases sampled in proportion to the size of each scene group. Specifically, we consider 1)~\textit{No exchange}, where there is no interaction between panoramic and perspective streams during generation, 2)~\textit{Global attention}, where we replace \panoattn with global attention over all tokens from both types of streams, and 3)~\textit{PanoExchange}, where we use our geometry-guided local attention.

\looseness=-1 As shown in Table~\ref{tab:ablation}, global attention improves video quality over independent generation, and \panoattn further improves all five metrics.

%% file: tables/tab_main.tex
\centering
\caption{\textbf{Quantitative comparison on PanoXAgent.} We evaluate the two agents' perspective videos on 533 test cases, grouped by camera motion. The first frame is excluded. Best and second-best results within each level are \textbf{bold} and \underline{underlined}.}
\label{tab:main-quality}
\fontsize{8}{9.5}\selectfont
\setlength{\tabcolsep}{1.6pt}
\renewcommand{\arraystretch}{1.28}
\begin{tabularx}{\textwidth}{l>{\hsize=1\hsize\linewidth=\hsize\centering\arraybackslash}X>{\hsize=1\hsize\linewidth=\hsize\centering\arraybackslash}X>{\hsize=1\hsize\linewidth=\hsize\centering\arraybackslash}X>{\hsize=0.78\hsize\linewidth=\hsize\centering\arraybackslash}X>{\hsize=1.22\hsize\linewidth=\hsize\centering\arraybackslash}X!{\hspace{3pt}}>{\hsize=1\hsize\linewidth=\hsize\centering\arraybackslash}X>{\hsize=1\hsize\linewidth=\hsize\centering\arraybackslash}X>{\hsize=1\hsize\linewidth=\hsize\centering\arraybackslash}X>{\hsize=0.78\hsize\linewidth=\hsize\centering\arraybackslash}X>{\hsize=1.22\hsize\linewidth=\hsize\centering\arraybackslash}X!{\hspace{3pt}}>{\hsize=1\hsize\linewidth=\hsize\centering\arraybackslash}X>{\hsize=1\hsize\linewidth=\hsize\centering\arraybackslash}X>{\hsize=1\hsize\linewidth=\hsize\centering\arraybackslash}X>{\hsize=0.78\hsize\linewidth=\hsize\centering\arraybackslash}X>{\hsize=1.22\hsize\linewidth=\hsize\centering\arraybackslash}X}
\toprule
\multirow{2}{*}{Method} & \multicolumn{5}{c}{\textbf{L1}} & \multicolumn{5}{c}{\textbf{L2}} & \multicolumn{5}{c}{\textbf{L3}} \\
\cmidrule(lr){2-6}\cmidrule(lr){7-11}\cmidrule(lr){12-16}
 & PSNR$\uparrow$ & SSIM$\uparrow$ & LPIPS$\downarrow$ & FID$\downarrow$ & FVD$\downarrow$ & PSNR$\uparrow$ & SSIM$\uparrow$ & LPIPS$\downarrow$ & FID$\downarrow$ & FVD$\downarrow$ & PSNR$\uparrow$ & SSIM$\uparrow$ & LPIPS$\downarrow$ & FID$\downarrow$ & FVD$\downarrow$ \\
\midrule
MultiWorld~\cite{multiworld} & 15.72 & 0.4349 & 0.3766 & \panotablesecond{33.78} & \panotablesecond{331.83} & 15.23 & 0.4316 & 0.4173 & \panotablesecond{23.89} & \panotablesecond{157.08} & 14.41 & 0.3845 & 0.4876 & \panotablesecond{14.32} & 148.66 \\
Solaris~\cite{solaris} & 16.49 & 0.4639 & \panotablesecond{0.3607} & 42.90 & 478.65 & 15.96 & 0.4637 & \panotablesecond{0.3940} & 34.28 & 409.33 & 16.44 & 0.4439 & \panotablesecond{0.4398} & 33.91 & 296.16 \\
Gamma-World~\cite{gammaworld} & \panotablesecond{17.18} & \panotablesecond{0.5071} & 0.3733 & 34.86 & 408.35 & \panotablesecond{16.12} & \panotablesecond{0.4907} & 0.4256 & 25.86 & 198.96 & \panotablesecond{16.87} & \panotablesecond{0.4934} & \panotablesecond{0.4398} & 19.04 & \panotablesecond{143.75} \\
\rowcolor{PanoTableOurs}
\textbf{PanoExchange} & \panotablebest{18.78} & \panotablebest{0.5543} & \panotablebest{0.2354} & \panotablebest{23.42} & \panotablebest{189.45} & \panotablebest{16.67} & \panotablebest{0.4909} & \panotablebest{0.3197} & \panotablebest{17.23} & \panotablebest{93.98} & \panotablebest{18.20} & \panotablebest{0.5332} & \panotablebest{0.3056} & \panotablebest{10.30} & \panotablebest{42.28} \\
\bottomrule
\end{tabularx}

%% file: tables/tab_multi_agent.tex
\centering
\caption{\textbf{Quantitative results of PanoExchange with more agents.} We evaluate all perspective streams on 50 test cases for each agent count. Best results are \textbf{bold}.}
\label{tab:multi-agent}
\fontsize{8}{9.5}\selectfont
\setlength{\tabcolsep}{2.5pt}
\renewcommand{\arraystretch}{1.28}
\begin{tabularx}{\textwidth}{l*{5}{>{\centering\arraybackslash}X}!{\hspace{6pt}}*{5}{>{\centering\arraybackslash}X}}
\toprule
\multirow{2}{*}{Method} & \multicolumn{5}{c}{\textbf{3 agents}} & \multicolumn{5}{c}{\textbf{4 agents}} \\
\cmidrule(lr){2-6}\cmidrule(lr){7-11}
 & PSNR$\uparrow$ & SSIM$\uparrow$ & LPIPS$\downarrow$ & FID$\downarrow$ & FVD$\downarrow$ & PSNR$\uparrow$ & SSIM$\uparrow$ & LPIPS$\downarrow$ & FID$\downarrow$ & FVD$\downarrow$ \\
\midrule
Gamma-World~\cite{gammaworld} & 13.454 & 0.3372 & 0.5939 & 45.62 & 467.04 & 14.139 & 0.3595 & 0.5874 & 46.97 & 429.14 \\
\rowcolor{PanoTableOurs}
\textbf{PanoExchange} & \panotablebest{15.161} & \panotablebest{0.3969} & \panotablebest{0.4291} & \panotablebest{25.06} & \panotablebest{150.03} & \panotablebest{15.610} & \panotablebest{0.4195} & \panotablebest{0.4180} & \panotablebest{23.02} & \panotablebest{100.87} \\
\bottomrule
\end{tabularx}

%% file: tables/tab_overlap.tex
\centering
\caption{\textbf{Jointly visible regions with two agents.} Best scores are \textbf{bold} and second-best scores are \underline{underlined}.}
\label{tab:overlap}
\fontsize{8}{14.5}\selectfont
\setlength{\tabcolsep}{2pt}
\renewcommand{\arraystretch}{1}
\begin{tabularx}{\linewidth}{l*{5}{>{\centering\arraybackslash}X}}
\toprule
\multirow{2}{*}{Method} & \multicolumn{2}{c}{Overlap} & \multicolumn{3}{c}{Reprojection}\\
\cmidrule(lr){2-3}\cmidrule(lr){4-6}
& PSNR$\uparrow$ & SSIM$\uparrow$ & PSNR$\uparrow$ & SSIM$\uparrow$ & MAE$\downarrow$ \\
\midrule
MultiWorld~\cite{multiworld} & 14.91 & 0.403 & 14.88 & 0.430 & 0.136 \\
Solaris~\cite{solaris} & \panotablesecond{15.54} & 0.438 & \panotablesecond{16.01} & 0.500 & \panotablesecond{0.118} \\
Gamma-World~\cite{gammaworld} & 15.22 & \panotablesecond{0.456} & 15.22 & \panotablesecond{0.528} & 0.135 \\
\rowcolor{PanoTableOurs}
\textbf{PanoExchange} & \panotablebest{16.94} & \panotablebest{0.488} & \panotablebest{16.52} & \panotablebest{0.537} & \panotablebest{0.104} \\
\bottomrule
\end{tabularx}

%% file: tables/tab_multi_agent_overlap.tex
\centering
\caption{\textbf{Jointly visible regions with three and four agents.} Results combine both settings. We use bidirectional Gamma-World. Best scores are \textbf{bold}.}
\label{tab:multi-agent-overlap}
\fontsize{8}{19}\selectfont
\setlength{\tabcolsep}{2pt}
\renewcommand{\arraystretch}{1}
\begin{tabularx}{\linewidth}{l*{5}{>{\centering\arraybackslash}X}}
\toprule
\multirow{2}{*}{Method} & \multicolumn{2}{c}{Overlap} & \multicolumn{3}{c}{Reprojection}\\
\cmidrule(lr){2-3}\cmidrule(lr){4-6}
& PSNR$\uparrow$ & SSIM$\uparrow$ & PSNR$\uparrow$ & SSIM$\uparrow$ & MAE$\downarrow$ \\
\midrule
Gamma-World~\cite{gammaworld} & 14.16 & 0.391 & 15.09 & 0.448 & 0.133 \\
\rowcolor{PanoTableOurs}
\textbf{PanoExchange} & \panotablebest{15.96} & \panotablebest{0.460} & \panotablebest{15.42} & \panotablebest{0.478} & \panotablebest{0.115} \\
\bottomrule
\end{tabularx}

%% file: figures/fig_qualitative_comparison.tex
\centering
\includegraphics[width=\textwidth,pagebox=cropbox]{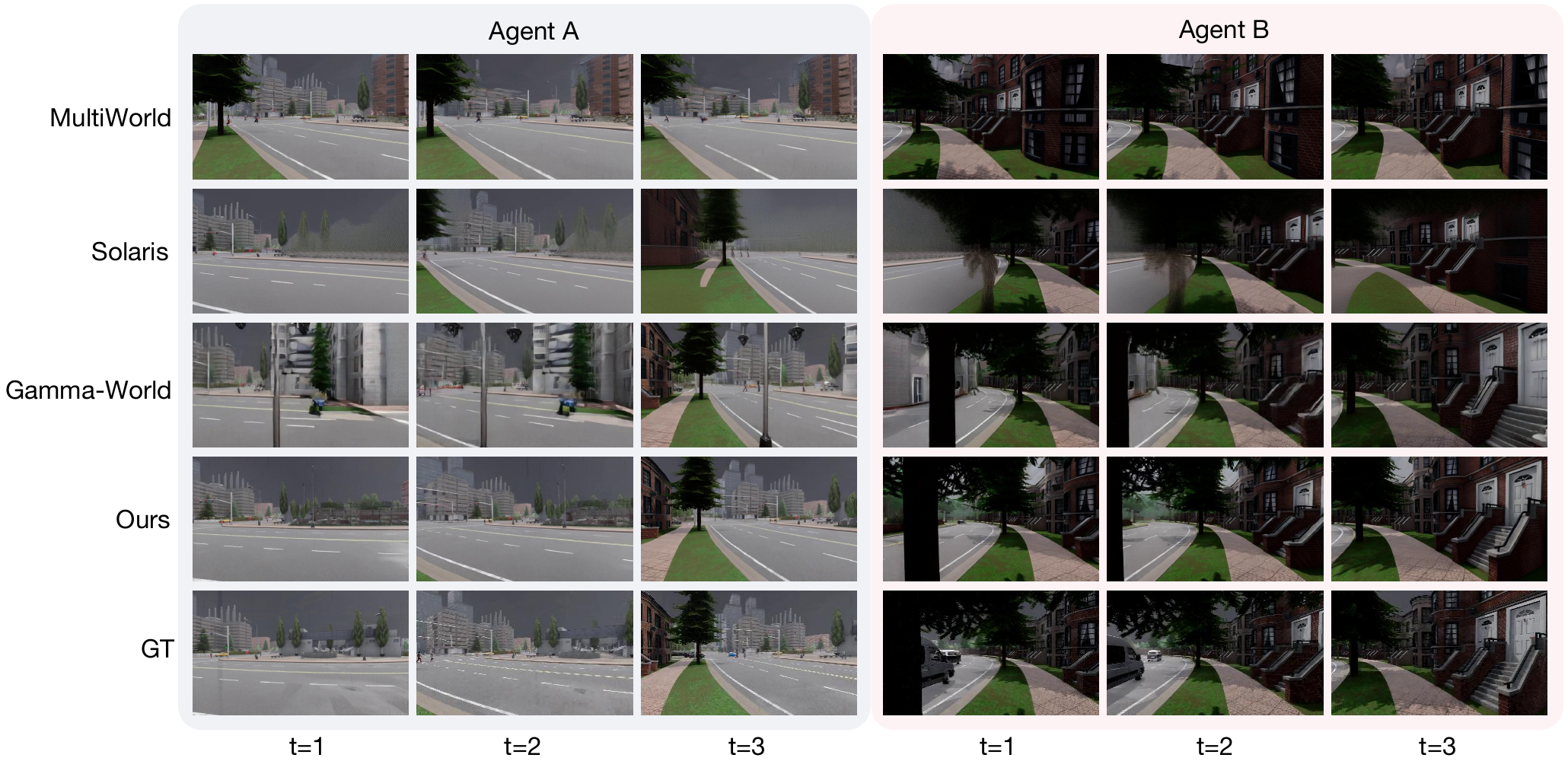}
\caption{\textbf{Qualitative comparison of multi-agent video generation.} Rows compare MultiWorld, Solaris, Gamma-World, \method (Ours), and ground truth (GT). The left and right groups show Agent A ($I_t^1$) and Agent B ($I_t^2$), respectively, at three sampled times.}
\label{fig:qualitative-comparison}

%% file: figures/fig_panorama_initialization.tex
\centering
\includegraphics[width=\textwidth,pagebox=cropbox]{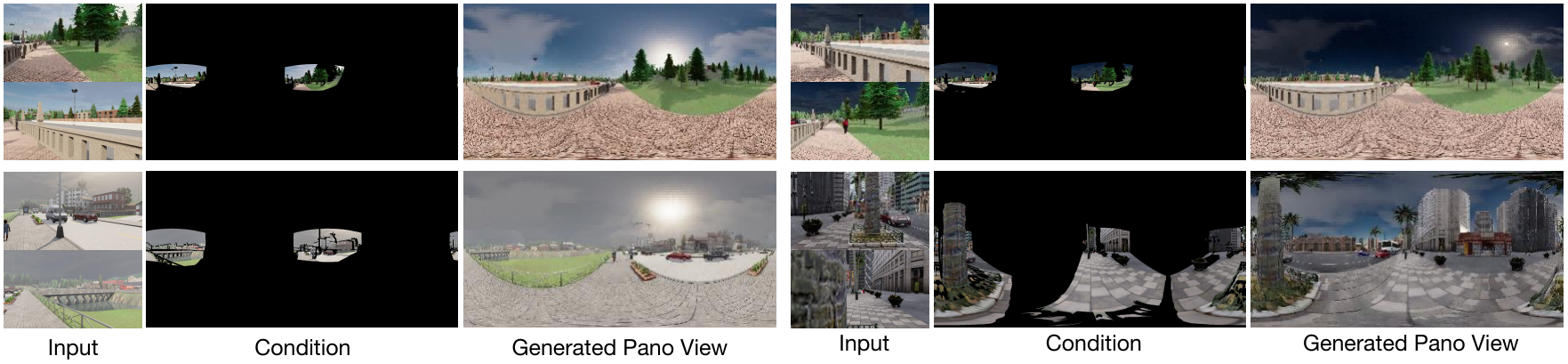}
\caption{\textbf{Shared panorama initialization.} Each example shows two input perspective images, their sparse panoramic projection $\tilde I_0^{P}$, and the completed panorama $I_0^{P}$. Black areas in the projection indicate regions without valid projected observations. The examples span different scene layouts and lighting conditions.}
\label{fig:panorama-initialization}

%% file: figures/fig_perspective_panorama_generation.tex
\centering
\includegraphics[width=\textwidth,pagebox=cropbox]{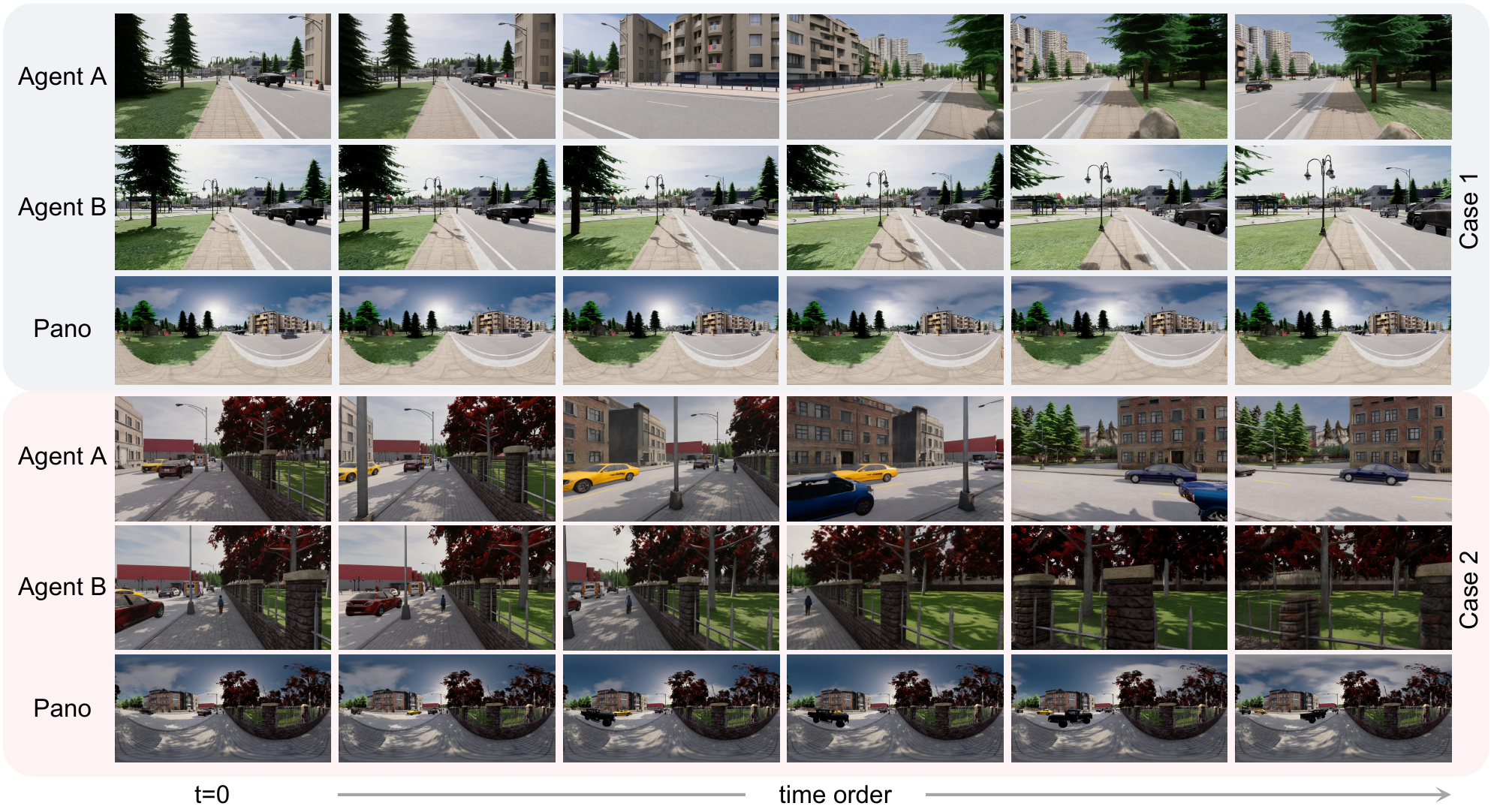}
\caption{\textbf{Multi-agent consistency under large camera rotations.} Each column shows Agent A, Agent B, and the shared panorama at the same timestamp.}
\label{fig:perspective-panorama-generation}

%% file: figures/fig_attention_map.tex
\centering
\includegraphics[width=\linewidth]{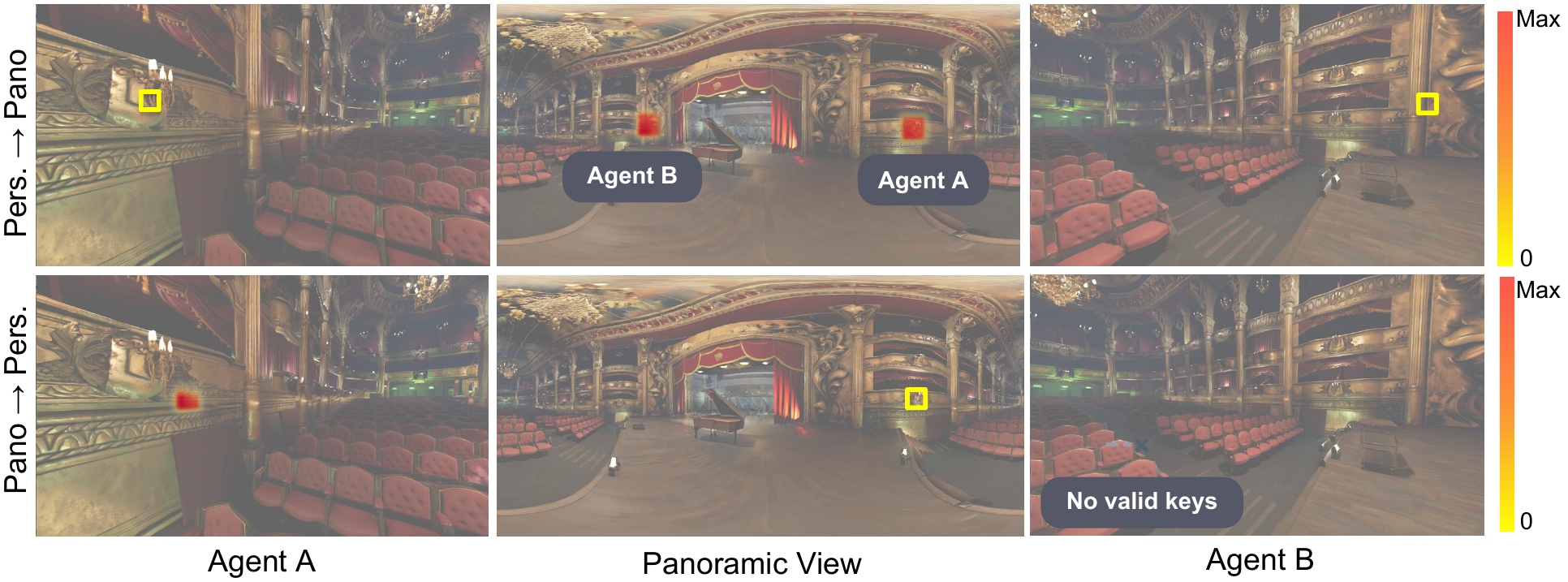}
\caption{\textbf{Attention maps of \panoattn.} Yellow boxes indicate the queries. Perspective tokens query the panorama in the top row, and a panoramic token queries the perspective views in the bottom row. We use the ground-truth initial panorama to visualize joint generation.}

\label{fig:attnmap}

%% file: tables/tab_ablation.tex
\centering
\caption{\textbf{Ablation study on feature exchange.} All three settings are evaluated on the same subset of 200 two-agent test cases. We report the quality of the two perspective videos.}
\label{tab:ablation}
\fontsize{9}{10.5}\selectfont
\setlength{\tabcolsep}{1.5pt}
\renewcommand{\arraystretch}{1.38}
\begin{tabularx}{\linewidth}{l*{5}{>{\centering\arraybackslash}X}}
\toprule
Setting & PSNR$\uparrow$ & SSIM$\uparrow$ & LPIPS$\downarrow$ & FID$\downarrow$ & FVD$\downarrow$ \\
\midrule
No exchange & 16.56 & 0.4717 & 0.3683 & 18.39 & 99.54 \\
Global attention & 17.09 & 0.4930 & 0.3464 & 17.73 & 83.06 \\
\rowcolor{PanoTableOurs}
\textbf{PanoExchange} & \panotablebest{18.32} & \panotablebest{0.5401} & \panotablebest{0.2963} & \panotablebest{12.97} & \panotablebest{48.77} \\
\bottomrule
\end{tabularx}

%% file: sec/6_conclusion.tex
\section{Conclusion}
\label{sec:conclusion}

We presented \method, a multi-agent world modeling framework that reformulates generation as joint prediction of a shared panoramic state and the agents' perspective observations. Representing this state as a panoramic video gives the agents a common, evolving scene context within a pretrained video generation framework. Our two-stage pipeline first initializes this state from the agents' observations through depth-guided alignment and panorama completion and then uses \panoattn to exchange geometrically corresponding features bidirectionally during joint generation. We also introduced PanoXAgent, a synchronized perspective and panoramic video dataset with three levels of camera motion and view overlap. Quantitative comparisons and ablations demonstrate improved video quality, while qualitative results show that the generated views retain a common scene layout even under large camera rotations.

\paragraph{Limitations and future work.} Our evaluation currently focuses on synthetic scenes. Extending this shared-state formulation to longer multi-agent interactions in real-world environments is an important direction for future work.

%% file: sec/7_llm_statement.tex
\section*{LLM Usage Statement}
We use language models for case planning, validation, and captioning in the construction of PanoXAgent, as described in Section~\ref{sec:data}. We also use AI-assisted tools to revise parts of the manuscript and check the reported results against the evaluation records. We take responsibility for the final content of this
work, including text, claims, or artifacts produced with the
aid of generative AI.

%% file: sec/X_supplementary.tex
\clearpage
\maketitlesupplementary
\appendix
\setcounter{section}{0}
\setcounter{table}{0}
\setcounter{figure}{0}
\setcounter{equation}{0}
\renewcommand{\thetable}{\Alph{table}}
\renewcommand{\thefigure}{\Alph{figure}}
\renewcommand{\theequation}{\Alph{equation}}
\ifdefined\theHsection
  \renewcommand{\theHtable}{supp.\arabic{table}}
  \renewcommand{\theHfigure}{supp.\arabic{figure}}
  \renewcommand{\theHequation}{supp.\arabic{equation}}
\fi

\microtypesetup{activate=true}
\makeatletter
\renewcommand{\paragraph}{\@startsection{paragraph}{4}{\z@}%
  {12pt plus 1.5pt minus 1pt}{-0.8em}{\normalfont\normalsize\bfseries}}
\makeatother
\clubpenalties 2 10000 0
\widowpenalty=10000
\brokenpenalty=3500
\captionsetup{skip=5pt}
\captionsetup[table]{singlelinecheck=false}
\setlength{\dbltextfloatsep}{12pt plus 1pt minus 1pt}
\setlength{\dblfloatsep}{12pt plus 1pt minus 1pt}

\begingroup
\linespread{1.055}\selectfont
\section{Implementation Details}
\label{app:pano-implementation}

In this section, we introduce the implementation of PanoExchange, including the architecture in Section~\ref{app:pano-architecture} and the training details in Section~\ref{app:pano-training}. Tables~\ref{tab:app-pano-architecture} and~\ref{tab:app-pano-training} report the key architecture and training settings, respectively.

\input{tables/supptab_implementation_training}

\subsection{Architecture Details}
\label{app:pano-architecture}

\paragraph{Details of shared panorama initialization.}
During the initialization phase, we use Depth Anything 3 (DA3)~\cite{depthanything3} to estimate depths $\hat D_0^i$ from the initial images $I_0^i$ with baseline-normalized poses relative to the first camera $C_0^1$. In each view, we select pixels with finite positive depth and filter out sky pixels. We then discard the remaining pixels whose DA3 confidence scores fall in the bottom $5\%$ to obtain a reliable point set. We reproject the points with the calibrated cameras and render them into the panoramic camera $C_0^P$ via ERP to obtain the sparse panorama condition $\tilde I_0^P$.

During the generation phase, we use the FLUX model~\cite{gimbal360,fluxfill}, which contains 57 DiT blocks. The first 19 dual-stream DiT blocks are based on separate image and text streams, with joint attention between the two streams. The following 38 single-stream blocks process the concatenated tokens of image and text. Each block uses multi-head attention with 24 heads of width 128. For shared panorama initialization, the image VAE uses circular padding along the panorama width and downsamples by a factor of 8. Each token concatenates 64 noisy latent channels, 64 masked-panorama latent channels, and 256 mask values from the corresponding $16\times16$ image patch, for a total of 384 channels. We decode the denoised latent and resize the completed panorama $I_0^P$ to $480\times960$ for video generation.

\paragraph{Details of joint generation.}
For joint generation, we use two DiT networks for the perspective and panoramic streams, respectively. All perspective streams share the same Wan2.2-Fun Camera Control DiT with 5B parameters, while the panoramic stream uses a separate Wan~2.2 TI2V-5B DiT~\cite{wan22}. Each DiT contains 30 blocks. We add a \panoattn layer after blocks $1,3,\ldots,27$ (indexed from 0), resulting in 14 exchange layers. A shared video VAE maps each 77-frame clip to 20 latent timesteps. We keep the latents of $I_0^i$ and $I_0^P$ fixed in their respective streams and assign their tokens timestep zero. The perspective patch input concatenates the current 48-channel latent, a 4-channel mask, and the 48-channel first-frame condition. The panorama uses its current latent directly. Both streams apply 3D rotary positional encoding and GELU feed-forward layers. Table~\ref{tab:app-pano-architecture} lists the latent sizes, token grids, and block dimensions. For camera control, we pack four frames of six-dimensional Pl\"ucker rays into a $24\times480\times832$ tensor per latent timestep and use a pixel unshuffle layer to allow the camera embedding to be added to the noisy frame latents.

\paragraph{Details of PanoExchange Attention.}
To establish geometric correspondences, we first build a triangular mesh based on valid DA3 depths of the initial perspective images and six $384\times384$ perspective crops from the initial panoramic frame. At each latent timestep, we cast a ray through the query patch center and four rays at offsets $(\pm 1/4,\pm 1/4)$ in token units. We retain up to two distinct surface hits. For each hit, we first check its visibility by projection and then bilinearly sample a fixed $3\times3$ key grid around the projected hit with a half-token radius on each axis. In \panoattn, this grid represents the neighborhood $\mathcal N(u_t^P)$ around the projected panoramic anchor $u_t^P$ and wraps at the ERP seam, yielding 9 keys per anchor. At each exchange layer, both panoramic and perspective tokens act as queries for the corresponding perspective and panoramic keys.

\subsection{Training Details}
\label{app:pano-training}

We train both stages with two agents (Table~\ref{tab:app-pano-training}), using the ground-truth initial panorama for Stage~2 training.

\paragraph{Training details of shared panorama initialization.}
We fine-tune FLUX at $960\times1920$ on 8 NVIDIA H20 GPUs for 6,000 steps. We use LoRA to adapt the attention and feed-forward projections of the pretrained checkpoint, with a LoRA rank of 16 and a scaling factor of 16. We use AdamW with a learning rate of $5\times10^{-5}$ for the LoRA parameters. We use a cosine learning rate schedule and BF16 mixed precision. We use 100 warmup training steps.

\paragraph{Training details of joint generation.}
We initialize our joint generation pipeline with the pretrained checkpoints in Table~\ref{tab:app-pano-architecture}. We jointly train the \panoattn layers and the LoRA adapters on 8 NVIDIA H20 GPUs, with a global batch size of 8. For the pretrained DiT blocks, we use LoRA to adapt the attention and feed-forward projections, with a LoRA rank of 64 and a scaling factor of 64. We use $\lambda_P=0.25$ for the panoramic loss in Eq.~\eqref{eq:flow-loss}. We replace text conditions with unconditional text context for 10\% of scenes and retain camera conditioning for augmentation. We use AdamW with a learning rate of $1\times10^{-5}$ for the \panoattn layers and LoRA adapters. We use a constant learning rate, gradient clipping of 1.0, and BF16 mixed precision.

\par\endgroup
\linespread{1.055}\selectfont
\section{PanoXAgent Dataset Details}
\label{app:pano-dataset}

\subsection{Dataset Construction}
\label{app:pano-trajectory-sampling}

\paragraph{Scenario sampling.}
\looseness=1 We sample scenarios from CARLA~\cite{carla} and SimWorld~\cite{ye2025simworld} using variable sampling parameters. Specifically, for weather sampling, we design 10 different weather profiles based on the uniform parameter intervals in Table~\ref{tab:app-pano-weather-sampling}, with weather parameters varying across cases. In CARLA, we survey sidewalk routes across 6 towns and retain 208 sites with sufficient clearance and ground support. Table~\ref{tab:app-pano-scene-sampling} lists the other sampling parameters. At each site, we vary starting positions, speeds, lateral offsets, and camera headings. We interpolate the motion profiles and check clearance along the agents' paths and the shared panoramic trajectory. We use a similar strategy for cases~from~SimWorld.

\input{figures/fig_trajectory_sampling}
\input{figures/suppfig_dataset_gallery}
\input{tables/supptab_scene_sampling}

\paragraph{Trajectory levels.}
Figure~\ref{fig:trajectory-bev} shows one example per level. In \textit{Level 1 (L1)}, the agents follow approximately straight paths with similar viewing directions. In \textit{Level 2 (L2)}, the agents follow arcs or gentle S-curves with independently varying headings. Each camera travels a randomly sampled distance between 2\,m and 12\,m, and we use bidirectional depth reprojection to check that the agents share visible scene regions in the initial observations. In \textit{Level 3 (L3)}, the agents make larger turns and follow diverging paths. Examples include moving in opposite directions or approaching before separating, which can expose new regions and reduce view overlap.

\paragraph{Agentic case authoring.}
We use GPT 6 for the agentic case authoring process. In the planning phase, we ask the agent to design the layout, place all assets in Unreal Engine, and check visibility from each camera. During rendering, we use a panoramic rig of six cubemap cameras. At each timestamp, we define the panoramic camera by the average position and orientation of the perspective cameras. We capture all views at the same simulation step and assemble the cube faces into an ERP panorama. Each clip contains 77 synchronized frames at 15~fps. We then use Qwen~3.8~Flash as the validator to assign each case a validity score and resample cases with scores below 0.5. We also use the same Qwen model for captioning.

\input{figures/suppfig_joint_generation_cases}

\newpage
\subsection{Dataset Gallery}
\label{app:pano-gallery}

Figure~\ref{fig:app-pano-gallery} illustrates the range of environments in PanoXAgent, including residential streets, public parks, industrial sites, and indoor spaces under different lighting conditions. The panorama situates both perspective views within the same scene and shows regions outside their fields of view.

\raggedbottom
\linespread{1.055}\selectfont
\section{Baseline Details}
\label{app:pano-baselines}

We fine-tune MultiWorld~\cite{multiworld}, Solaris~\cite{solaris}, and Gamma-World~\cite{gammaworld} according to their respective training schedules on our PanoXAgent dataset for a fair comparison. Each method receives the agents' initial observations and camera trajectories converted to its native control format. We run MultiWorld separately for each agent, using both initial images as shared environment context. Solaris and the bidirectional variant of Gamma-World generate the perspective streams jointly. We score the perspective outputs at $480\times832$.

\newpage
\section{Additional Results}
\label{app:pano-qualitative}

\paragraph{Additional visualization results.}
Figure~\ref{fig:app-pano-additional-scenes} further shows visualization results for two cases constructed in SimWorld. We use the ground-truth initial panorama to illustrate the joint generation stage. In Case~1, the perspective streams reveal different parts of the stone pillars and broken walls, while the panorama maintains the surrounding ruins and mountain backdrop. In Case~2, the agents observe the stage, curtains, and seating from different directions within the theater layout shown by the panorama. These examples illustrate how the shared panoramic stream provides a common scene context for the evolving perspective views in different environments.

\paragraph{Visual comparisons with three and four agents.}
We present additional visual results with three and four agents in Figures~\ref{fig:app-pano-three-agent} and~\ref{fig:app-pano-four-agent}. PanoExchange better matches the reference framing on the residential street and at the intersection than Gamma-World, the only baseline evaluated with more than two agents. Although trained in the two-agent setting, \method can generate additional perspective streams while using a single shared panorama.

\clearpage
\linespread{1}\selectfont
\microtypesetup{activate=true}
\input{figures/suppfig_three_agent_comparison}
\input{figures/suppfig_four_agent_comparison}

%% file: tables/supptab_implementation_training.tex
\begin{table*}[t]
\centering
\renewcommand{\arraystretch}{1.25}
\caption{\textbf{Configuration for the perspective DiT and panoramic DiT in PanoExchange.}}
\label{tab:app-pano-architecture}
\small
\setlength{\tabcolsep}{6pt}
\begin{tabularx}{\textwidth}{l*{2}{>{\centering\arraybackslash}X}}
\toprule
\rowcolor{PanoTableTier}
\textbf{Parameter} & \textbf{Perspective DiT} & \textbf{Panoramic DiT} \\
\midrule
Initialization & Wan2.2-Fun-5B-Control-Camera & Wan2.2 TI2V-5B + panorama LoRA \\
Camera conditioning & Pl\"ucker ray adapter & Camera self-attention \\
Frame resolution ($H\times W$) & $480\times832$ & $480\times960$ \\
VAE latent ($C\times T\times H\times W$) & $48\times20\times30\times52$ & $48\times20\times30\times60$ \\
Patch input ($C\times T\times H\times W$) & $100\times20\times30\times52$ & $48\times20\times30\times60$ \\
Token grid ($T\times H\times W$) & $20\times15\times26$ & $20\times15\times30$ \\
Tokens per stream & $7{,}800$ & $9{,}000$ \\
\midrule
Hidden and FFN dimensions & \multicolumn{2}{c}{$3072$ and $14336$} \\
Number of blocks & \multicolumn{2}{c}{$30$} \\
Self-attention heads & \multicolumn{2}{c}{$24$ heads of dimension $128$} \\
Text context & \multicolumn{2}{c}{$512$ tokens of dimension $4096$ before projection} \\
Output channels & \multicolumn{2}{c}{$48$} \\
Latent patch size & \multicolumn{2}{c}{$1\times2\times2$} \\
Positional encoding & \multicolumn{2}{c}{3D rotary positional encoding} \\
Exchange insertions & \multicolumn{2}{c}{After blocks $1,3,\ldots,27$ (zero-based indices)} \\
Exchange width and heads & \multicolumn{2}{c}{$256$ and $4$} \\
\bottomrule
\end{tabularx}

\par\vspace{10pt}
\captionsetup{type=table}
\caption{\textbf{Training configuration for both stages of \method.}}
\label{tab:app-pano-training}
\small
\setlength{\tabcolsep}{6pt}
\begin{tabularx}{\textwidth}{l*{2}{>{\centering\arraybackslash}X}}
\toprule
\rowcolor{PanoTableTier}
\textbf{Stages} & \textbf{Shared Panorama Initialization} & \textbf{Joint Generation} \\
\midrule
Optimizer & AdamW & AdamW \\
Max learning rate & $5\times10^{-5}$ & $1\times10^{-5}$  \\
Min learning rate & $0$  & $1\times10^{-5}$  \\
Learning rate schedule & cosine & constant \\
Optimizer betas & $(0.9,0.999)$ & $(0.9,0.999)$ \\
Weight decay & $0.01$ & $0.01$ \\
Global batch size & $64$ & $8$ \\
Warmup steps & $100$ & 0 \\
Training steps & 6,000 & Varies by setting \\
Generation loss & Flow matching & Eq.~\eqref{eq:flow-loss} \\
Model & FLUX & Wan~2.2  \\
LoRA rank / $\alpha$ & $16/16$ & $64/64$ \\
Gradient clipping & $1.0$ & $1.0$ \\
Mixed precision & BF16 & BF16 \\
\bottomrule
\end{tabularx}
\end{table*}

%% file: figures/fig_trajectory_sampling.tex
\begin{figure*}[!t]
\centering
\includegraphics[width=\textwidth]{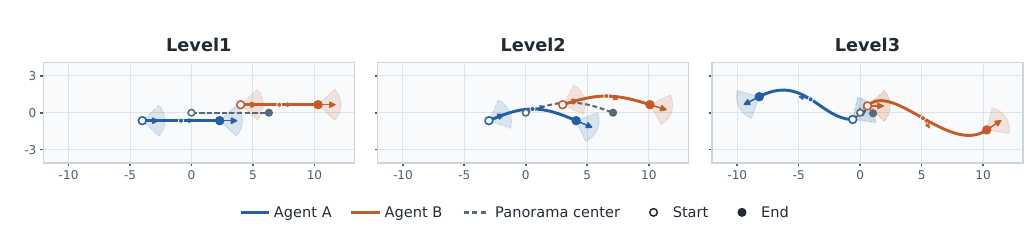}
\caption{\textbf{Camera trajectories in PanoXAgent.} The three plots show the trajectories of Agents A and B and their shared panoramic camera center for L1, L2, and L3, respectively.}
\label{fig:trajectory-bev}
\end{figure*}

%% file: figures/suppfig_dataset_gallery.tex
\begin{figure*}[!t]
  \centering
\includegraphics[width=\textwidth]{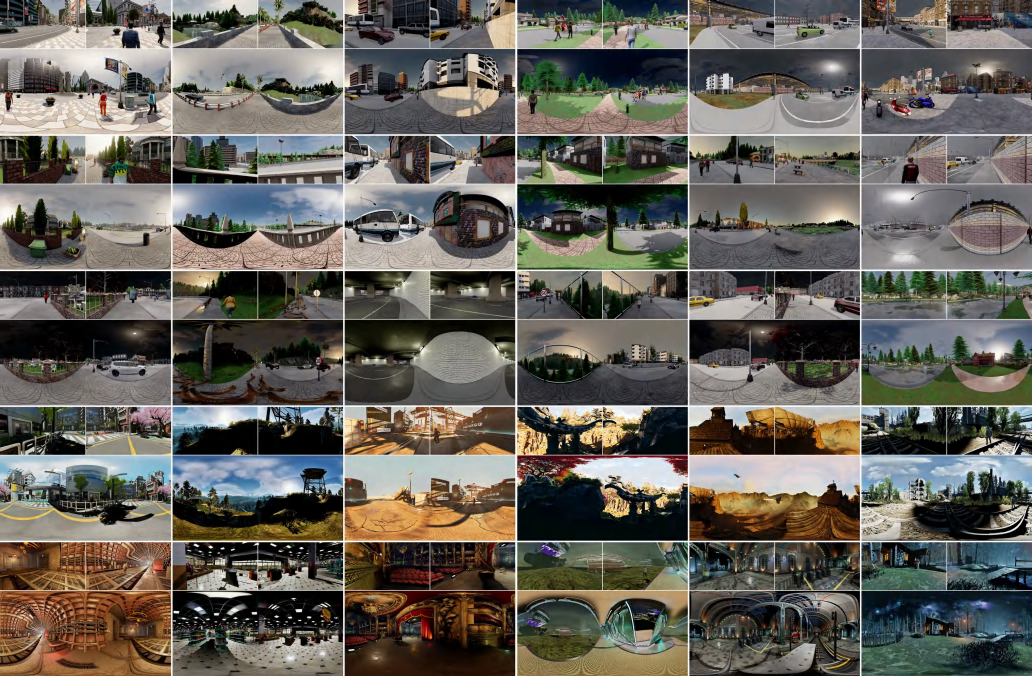}
\caption{\textbf{PanoXAgent dataset gallery.} The grid contains raw data triplets from
our dataset. Each triplet shows the two perspective views side by side above their shared panorama. The first three rows contain CARLA scenes and the last two contain SimWorld scenes.}
\label{fig:app-pano-gallery}
\end{figure*}

%% file: tables/supptab_scene_sampling.tex
\begin{table*}[!t]
\centering
\small
\setlength{\tabcolsep}{3.5pt}
\renewcommand{\arraystretch}{1.405}
\caption{\textbf{Weather sampling in PanoXAgent.} We sample 10 weather profiles using the uniform parameter intervals below. }
\label{tab:app-pano-weather-sampling}
\begin{tabularx}{\textwidth}{l*{7}{>{\centering\arraybackslash}X}}
\toprule
\rowcolor{PanoTableTier}
\textbf{Profile} & \textbf{Cloudiness} & \textbf{Rain} & \textbf{Puddles} & \textbf{Wind} & \textbf{Fog} & \textbf{Wetness} & \textbf{Sun altitude} \\
\midrule
Clear day         & $[0,18]$  & $0$       & $0$       & $[5,20]$  & $[0,1]$  & $[0,5]$   & $[35,70]$ \\
Scattered clouds  & $[20,45]$ & $0$       & $[0,5]$   & $[10,30]$ & $[0,2]$  & $[0,15]$  & $[25,65]$ \\
Bright overcast   & $[65,90]$ & $0$       & $[0,15]$  & $[10,35]$ & $[1,4]$  & $[0,20]$  & $[30,65]$ \\
Wet after rain    & $[15,55]$ & $0$       & $[30,70]$ & $[5,25]$  & $[0,3]$  & $[65,95]$ & $[22,60]$ \\
Light rain        & $[60,85]$ & $[10,25]$ & $[20,50]$ & $[15,35]$ & $[1,5]$  & $[50,85]$ & $[30,65]$ \\
Moderate rain     & $[75,95]$ & $[30,50]$ & $[40,75]$ & $[20,45]$ & $[2,8]$  & $[75,95]$ & $[35,65]$ \\
Light haze        & $[10,40]$ & $0$       & $[0,5]$   & $[5,20]$  & $[8,16]$ & $[0,15]$  & $[25,60]$ \\
Clear low sun     & $[0,20]$  & $0$       & $0$       & $[5,20]$  & $[0,2]$  & $[0,10]$  & $[7,17]$ \\
Wet low sun       & $[20,55]$ & $0$       & $[25,65]$ & $[10,30]$ & $[1,4]$  & $[60,90]$ & $[9,20]$ \\
Breezy clouds     & $[35,70]$ & $0$       & $[0,10]$  & $[30,48]$ & $[0,3]$  & $[0,20]$  & $[30,65]$ \\
\bottomrule
\end{tabularx}
\end{table*}

\begin{table*}[!t]
\centering
\small
\setlength{\tabcolsep}{9pt}
\renewcommand{\arraystretch}{1.405}
\captionsetup{justification=raggedright}
\caption{\textbf{Additional scene sampling in PanoXAgent.} We sample backgrounds, lighting, fog, traffic signals, population, and \mbox{vehicle/pedestrian parameters.}}
\label{tab:app-pano-scene-sampling}
\begin{tabularx}{\textwidth}{l >{\hspace{10pt}}l >{\centering\arraybackslash}X}
\toprule
\rowcolor{PanoTableTier}
\textbf{Category} & \textbf{Parameter} & \textbf{Sampling range or choices} \\
\midrule
Background & Map pool & Town01, Town02, Town03, Town04, Town05, Town10 \\
Lighting & Sun azimuth & $[0,360]^\circ$ \\
Fog & Start distance $|$ falloff  & [35m, 100m] $|$ 0.2m  \\
Traffic Signals & Time of green $|$ yellow $|$ red & [8s, 20s] $|$ [2.5s, 4s] $|$ [8s, 22s] \\
Population & Number of vehicles $|$ pedestrians & $\{12,16,\ldots,48\}$ $|$ $\{4,7,10,13,16\}$ \\
Vehicle & Type & Uniform over available vehicles  \\
Two-wheel Vehicle & Bicycle probability & $[0.35,0.75]$  \\
Two-wheel Vehicle & Speed of bicycle $|$ motorcycle & [12km/h, 20km/h] $|$ [20km/h, 30km/h] \\
Four-wheel Vehicle & Initial speed reduction from limit & [0, 40km/h] \\
Four-wheel Vehicle & Vehicle following distance & [1.8m, 5.0m] \\
Four-wheel Vehicle & Lane-change percentage & $\{0\%,2\%,5\%,10\%\}$ \\
Pedestrian & Walking speed  & [0.7m/s, 2.0m/s] \\
Pedestrian & Pause probability & $0.4$ \\
\bottomrule
\end{tabularx}

\end{table*}

%% file: figures/suppfig_joint_generation_cases.tex
\begin{figure*}[tp]
\centering
\includegraphics[width=\textwidth]{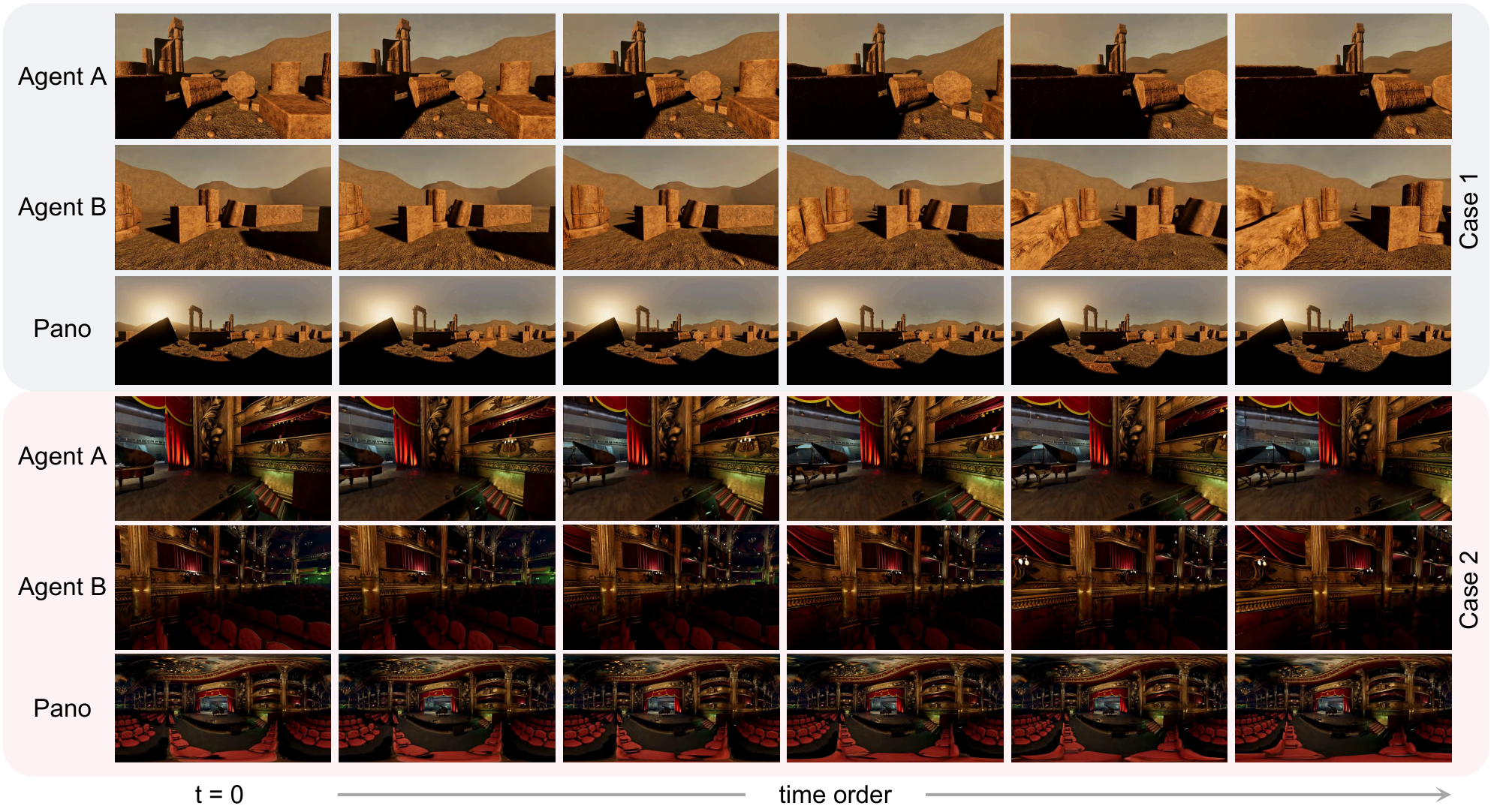}
\caption{\textbf{Additional joint perspective and panoramic generation.} Each case shows Agent A, Agent B, and their shared panorama at six selected times in chronological order. Case~1 depicts desert ruins, and Case~2 depicts a theater interior. Each column contains synchronized perspective and panoramic views. We use the ground-truth panorama at $t=0$ to examine the joint generation stage in both cases.}
\label{fig:app-pano-additional-scenes}
\end{figure*}

%% file: figures/suppfig_three_agent_comparison.tex
\begin{figure*}[p]
\centering
\includegraphics[width=.90\textwidth]{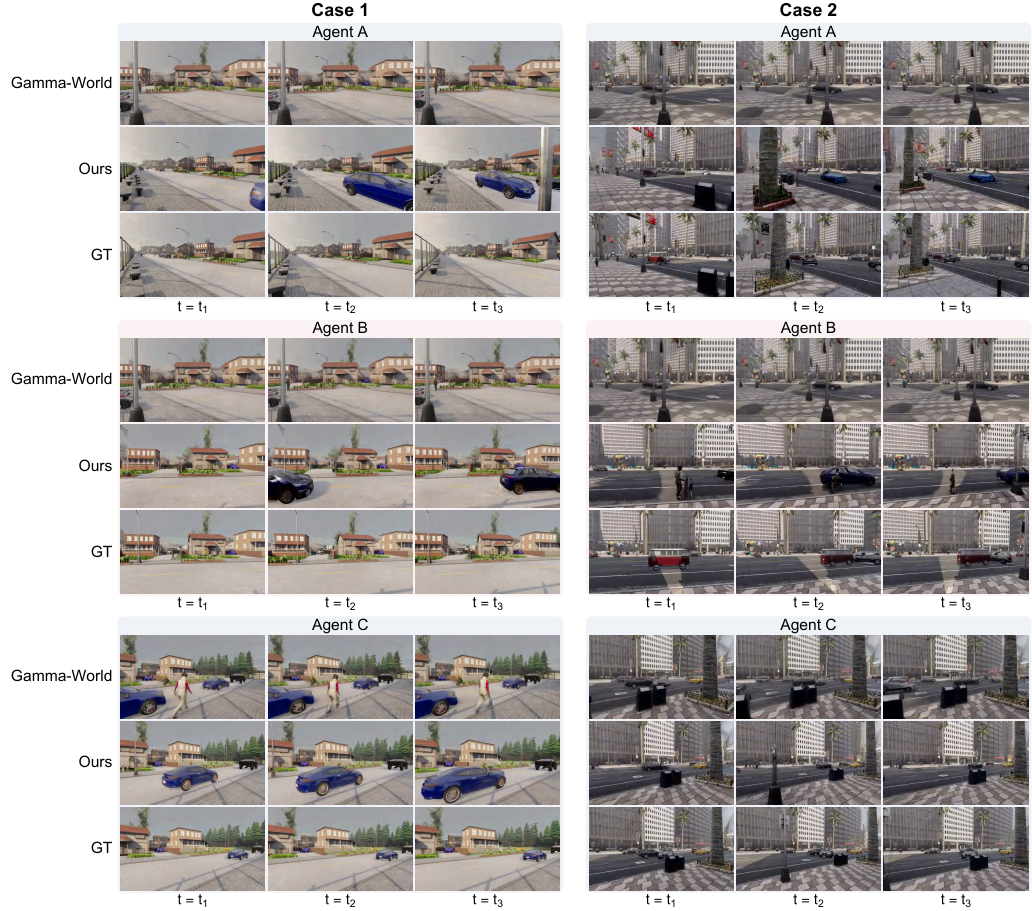}
\caption{\textbf{Qualitative comparison with three agents.} Each case column shows Agents A, B, and C from top to bottom. For each agent, the rows show Gamma-World, PanoExchange (Ours), and ground truth (GT). The labels $t_1$, $t_2$, and $t_3$ denote three selected frames in chronological order. Frame indices are matched across methods and ground truth within each agent and may vary across agents.}
\label{fig:app-pano-three-agent}
\par\vspace{15pt}
\input{figures/fig_failure_case}
\end{figure*}

%% file: figures/fig_failure_case.tex
\captionsetup{type=figure}
\begin{minipage}[c]{.56\textwidth}
  \centering
  \includegraphics[width=\linewidth]{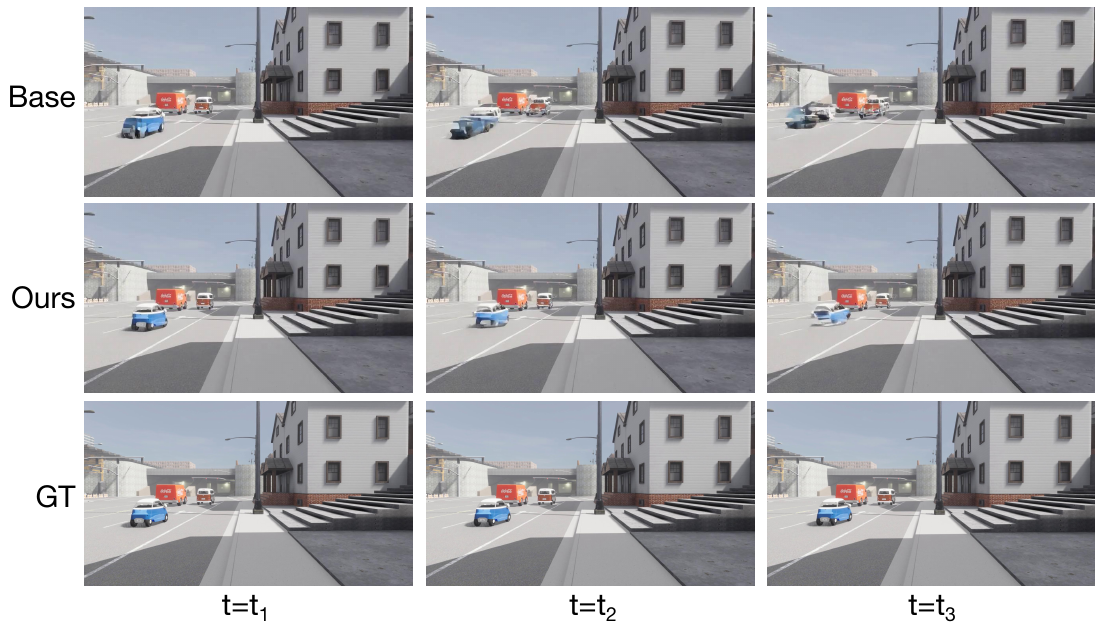}
\end{minipage}\hfill
\begin{minipage}[c]{.415\textwidth}
  \captionsetup{position=top,skip=0pt}
  \caption{\textbf{Failure case with object deformation.} Rows show the base video model, PanoExchange (Ours), and ground truth (GT) at three matched times. Both generated sequences exhibit deformation and position drift of the blue car relative to GT.}
\label{fig:failure-case}
  \par
  \normalsize
  \paragraph{Failure case.}
Figure~\ref{fig:failure-case} shows a residual failure in the foreground blue car. Its shape changes and its position drifts relative to the reference sequence, while the ground-truth car remains stable across the selected times. Similar deformation and motion artifacts are already visible in the standalone prediction of the base video model and remain in \method. The shared panoramic state coordinates context across views, but local appearance and motion errors can persist.
\end{minipage}

%% file: figures/suppfig_four_agent_comparison.tex
\begin{figure*}[p]
  \centering
\includegraphics[width=\textwidth]{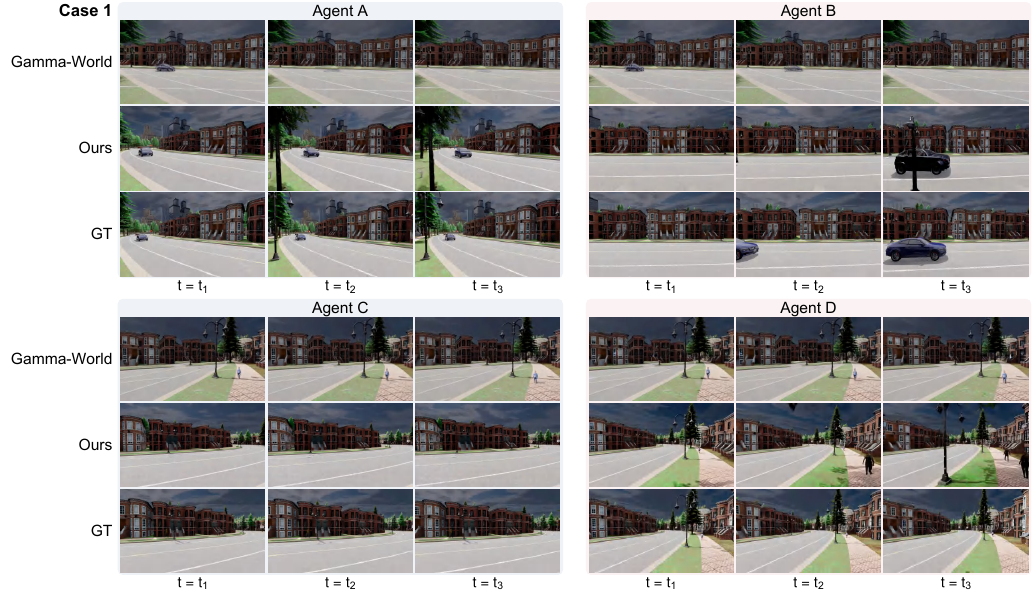}\par\vspace{6pt}
\includegraphics[width=\textwidth]{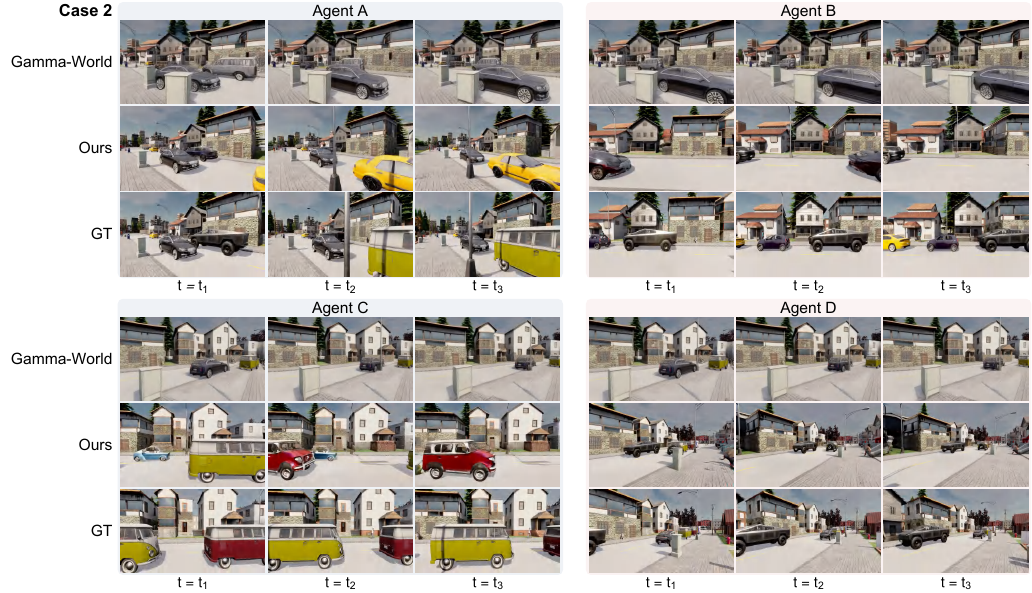}
\caption{\textbf{Qualitative comparison with four agents.} Agents A and B appear above Agents C and D in each case. Method rows and the labels $t=t_1$, $t=t_2$, and $t=t_3$ follow Figure~\ref{fig:app-pano-three-agent}.}
\label{fig:app-pano-four-agent}
\end{figure*}